\pdfoutput=1
\documentclass{bmvc2k}

\title{SignFML: Gloss-Free Sign Language Production via Multi-Scale Latent Flow Matching}

\addauthor{Kieu T. T. Vo}{vttkieu.sdh231@hcmut.edu.vn}{1}
\addauthor{Tho T. Quan$^{\dagger}$}{qttho@hcmut.edu.vn}{1}

\addinstitution{
 Faculty of Computer Science and Engineering, \\
 Ho Chi Minh City University of Technology (HCMUT), \\
 VNU-HCM, Ho Chi Minh City, Vietnam
}

\runninghead{Vo and Quan}{SignFML: Latent Flow Matching for SLP}

\def\etal{\emph{et al}\bmvaOneDot}

\usepackage{amssymb}
\usepackage{booktabs}
\usepackage{tabularx}
\usepackage{pifont}
\usepackage{float}
\begin{document}

\maketitle

\makeatletter
\BMVA@blfootnote{\hfill$^{\dagger}$Corresponding author.}
\makeatother

\begin{abstract}
Sign Language Production (SLP) aims to generate realistic signing motion from spoken text. However, it remains notoriously challenging due to the high dimensionality of pose sequences and the inherently one-to-many nature of sign language. While recent diffusion-based methods improve visual fidelity, they incur prohibitive computational costs and often suffer from temporal inconsistencies when operating directly in high-dimensional pose spaces. To address these limitations, we propose SignFML, a novel gloss-free framework that models sign motion within a compact latent space via conditional flow matching. By decoupling representation learning from generation, SignFML ensures stable training even under the low-resource regimes typical of SLP. Our architecture introduces a multi-scale flow mechanism with coarse-to-fine velocity decomposition to jointly capture global trajectory structures and fine-grained articulatory dynamics. Furthermore, an SLT Perceptual Loss explicitly enforces sentence-level linguistic fidelity through back-translation supervision. Extensive experiments on the PHOENIX-2014T benchmark demonstrate that SignFML establishes highly competitive performance among gloss-free methods, achieving a BLEU-4 of 12.58 and a WER of 81.51. Notably, our approach rivals strong gloss-conditioned baselines while requiring up to an order of magnitude fewer function evaluations (NFEs) than diffusion-based approaches. Code and pretrained checkpoints are available at \url{https://github.com/ThanhKieuVT/SignFML-BMVC2026}.
\end{abstract}

\section{Introduction}
\label{sec:intro}

Sign language serves as the primary means of communication 
for an estimated 70 million Deaf and Hard-of-Hearing (DHH) 
individuals worldwide~\cite{WFD2023}, operating as a fully 
developed natural language with its own grammar and rich 
linguistic structure~\cite{Sandler2006,Brentari2010}.
However, most public services and media still lack accessible 
sign language content. Qualified interpreters are scarce, 
and automated alternatives remain immature.
Sign Language Production (SLP) addresses this gap by 
generating realistic sequences of sign poses from spoken 
or written sentences.
While Sign Language Recognition (SLR)~\cite{rwh,wla,sl} and 
Sign Language Translation (SLT)~\cite{Camgoz2018,Camgoz2020,csl} 
have seen rapid progress, SLP remains comparatively understudied despite being 
equally vital for accessibility.

The slow progress in SLP is primarily driven by several 
non-trivial algorithmic and data bottlenecks.
First, the standard PHOENIX-2014T~\cite{Camgoz2018} benchmark 
contains only around 8,000 sentence-pose pairs, a modest 
amount for training high-fidelity models.
More importantly, production is inherently a one-to-many 
problem: a single sentence can be expressed by multiple 
valid signing trajectories with different timing, spatial 
emphasis and style.
In this setting, training with point-wise reconstruction 
against a single reference often leads to overly smooth 
averaged outputs, a phenomenon widely recognized as 
``lazy motion''~\cite{Saunders2021}.

To address these geometric and temporal complexities, 
the field has progressively shifted from gloss-supervised 
pipelines toward end-to-end gloss-free generation and 
from deterministic regression toward generative modeling.
Although current state-of-the-art generative approaches based on diffusion 
models offer promising synthesis quality, their reliance on iterative 
stochastic denoising demands hundreds of function evaluations (NFEs). 
This incurs prohibitive computational costs and introduces occasional 
temporal inconsistencies. Consequently, Flow Matching~\cite{Lipman2022} 
has emerged as a highly efficient and principled alternative, learning 
continuous ODE trajectories along optimal transport paths. By featuring 
straight transport paths and avoiding stochastic error accumulation,
Flow Matching provides stable ODE integration that is particularly 
advantageous for low-resource datasets, while simultaneously drastically 
reducing sampling steps.

In this work, we propose \textbf{SignFML}, a gloss-free 
SLP framework that addresses the high computational cost 
and sampling instability of diffusion models through 
conditional Latent Flow Matching.
By operating in the compact latent space of a hierarchical 
pose autoencoder, our method decouples representation 
learning from generation, enabling stable training on 
small-scale sign datasets.
To improve early ODE integration, we formulate a 
coarse-to-fine velocity decomposition: a lightweight 
Transformer prior first predicts the global motion 
direction, while the main flow block refines local 
residual dynamics.
Finally, to preserve linguistic meaning, we introduce 
an SLT Perceptual Loss that provides translation-level 
semantic supervision through a frozen back-translation 
encoder.

In summary, the primary contributions of this work 
are as follows:
\begin{itemize}
    \item We present a Multi-Scale Latent Flow Matching 
    framework for SLP that captures multi-resolution 
    motion dynamics within a structured 256-D latent 
    pose space. With this framework, we achieve competitive 
    state-of-the-art performance on PHOENIX-2014T with a BLEU-4 
    of 12.58, outperforming competitive gloss-free and gloss-conditioned 
    baselines with $10\times$ fewer NFEs.
    \item We introduce a coarse-to-fine velocity 
    decomposition strategy using a Transformer Prior 
    to provide global directional guidance and stabilize 
    velocity predictions during early ODE integration.
    \item We design an SLT Perceptual Loss that uses
    a frozen back-translation encoder to provide
    cross-modal, sentence-level semantic supervision 
    for generated trajectories.
\end{itemize}
\section{Related Work}
\label{sec:related}

\noindent\textbf{Sign Language Production.} 
Prior works have explored a broad range of approaches to address 
the complexities of SLP. Following the rise of deep learning, 
Stoll~\etal~\cite{Stoll2018} introduced a multi-stage pipeline 
that combines neural machine translation with GAN-based pose 
generation through an intermediate gloss representation. 
Saunders~\etal~\cite{Saunders2020} later proposed Progressive 
Transformers, the first end-to-end framework capable of generating 
continuous sign pose sequences directly from text. This approach 
was subsequently extended with Mixture Density Networks~\cite{Saunders2021} 
and Skeletal Graph Self-Attention~\cite{Saunders2022} to improve 
motion modeling and spatial representation learning.
Gloss-free approaches were later investigated by 
Zelinka and Kanis~\cite{Zelinka2020} and Huang~\etal~\cite{Huang2021}, 
with the latter adopting non-autoregressive decoding to alleviate 
error accumulation during generation. More recently, 
Hwang~\etal~\cite{Hwang2024} further advanced gloss-free SLP 
through discrete motion representations, while 
Fang~\etal~\cite{Fang2024} introduced SignLLM, an autoregressive 
LLM-based framework that sequentially decodes motion tokens.
Despite these advances, traditional deterministic approaches 
still suffer from a fundamental limitation: optimizing 
$\ell_2$ reconstruction loss against a single reference sequence 
often collapses the inherent diversity of natural signing into 
temporally averaged poses, a phenomenon commonly referred to as 
the ``lazy motion'' problem~\cite{Saunders2021}. To address this 
issue, recent studies have increasingly shifted toward generative 
modeling paradigms that aim to capture the full distribution of 
natural sign motion rather than relying on deterministic 
point-wise reconstruction.

\vspace{2pt}
\noindent\textbf{Generative Models for SLP.}
To address the inherent one-to-many mapping in sign language, 
early generative models explored stochastic pose synthesis. 
In particular, adversarial training~\cite{Saunders2020AdversarialTF} 
and Mixture Density Networks (MDNs)~\cite{Saunders2021} were 
introduced to model continuous pose distributions. However, 
adversarial methods often suffer from training instability and 
mode collapse, whereas MDN-based approaches tend to produce 
over-smoothed motions due to averaging across multiple modes.
More recently, diffusion models have emerged as a robust 
alternative for probabilistic motion generation. 
G2P-DDM~\cite{Xie2024} combines VQ-VAE with discrete diffusion, 
while GCDM~\cite{GCDM2024} employs continuous diffusion coupled 
with a multi-hypothesis strategy.
Baltatzis~\etal~\cite{Baltatzis2024} further extended diffusion 
models to text-driven 3D avatar generation, and 
Sign-IDD~\cite{SignIDD2025} introduced iconicity disentanglement 
for accurate skeletal supervision.
Despite their improved diversity, diffusion-based methods rely 
on iterative stochastic denoising in high-dimensional pose space, 
resulting in substantial computational costs and occasional 
temporal inconsistencies. While accelerated samplers such as 
DDIM and DPM-Solver significantly reduce the number of function 
evaluations (NFEs) in image synthesis, their direct application 
to SLP remains limited by the scarce paired training data and 
the complexity of continuous human motion. In this domain, 
aggressive step reduction often introduces compounding sampling 
errors. To the best of our knowledge, existing SLP diffusion 
models have not demonstrated quality preservation below 100 NFEs.

To overcome these limitations, flow-based models offer a more 
principled alternative by replacing stochastic denoising with 
deterministic ODE transport.
SignFlow~\cite{SignFlow2025} applied conditional OT-CFM directly 
in raw pose space. However, it reports results exclusively on the 
CSL-Daily dataset (Chinese Sign Language), which uses a different 
skeleton format, vocabulary, and evaluation protocol from 
PHOENIX-2014T (German Sign Language), precluding direct numerical 
comparison under identical settings.
SignSparK~\cite{SignSparK2026} targets multilingual SLP via sparse 
keyframe conditioning, a fundamentally different task formulation 
from the text-conditioned, gloss-free generation addressed here; 
moreover, neither code nor pretrained weights were publicly 
available at the time of submission, preventing controlled 
reproduction on the PHOENIX-2014T benchmark.
Building on this line of work, SignFML performs generation 
within a compact 256-D latent space learned by a frozen 
autoencoder, rather than in raw pose space. 
Our ablation (Section~\ref{sec:ablation}) confirms 
that latent-space generation substantially outperforms raw-space 
flow matching under identical conditions. Furthermore, SignFML 
introduces an SLT Perceptual Loss for sentence-level semantic 
supervision, which is absent in both SignFlow and SignSparK. 
By operating in a continuous-latent space, our formulation 
contrasts with discrete-token approaches~\cite{Hwang2024,Xie2024} 
and autoregressive LLMs~\cite{Yin2024,Fang2024} by prioritizing 
trajectory smoothness and parallel ODE-based sampling, avoiding 
both tokenization artifacts and autoregressive inference overhead.

\vspace{2pt}
\noindent\textbf{Flow Matching and Latent Generative Models.}
Flow Matching~\cite{Lipman2022} provides an efficient alternative 
to diffusion models by learning deterministic vector fields along 
straight conditional transport paths, instead of simulating 
stochastic denoising chains.
Latent Diffusion Models~\cite{Rombach2022} demonstrate that 
operating in a compressed latent space reduces computational 
cost while preserving semantic quality.
FLOAT~\cite{FLOAT2025} applies latent flow matching to
audio-driven talking-portrait generation. While it shows the
potential of this approach for human motion, it targets a
different modality and does not address key SLP challenges,
such as gloss-free text-to-sign alignment and linguistic
fidelity evaluated through back-translation.
More broadly, conditional human generation has advanced through
unified pose-guided frameworks such as IMAGPose~\cite{Shen2024ImagPose}
and customizable appearance-control models such as
IMAGDressing-v1~\cite{Shen2025ImagDressing}. Although these methods
target photorealistic image synthesis rather than temporally
continuous skeletal signing, they share our setting of conditioning
generation on structured human pose, and motivate future extensions
of SignFML toward appearance-conditioned, full-body avatar rendering.
SignFML adapts latent flow matching for SLP by introducing 
a coarse-to-fine velocity decomposition (Section~\ref{sec:dual_vel}) 
and an SLT Perceptual Loss (Section~\ref{sec:slt_loss}). These 
designs encourage the generated trajectories to remain both 
temporally coherent and linguistically faithful.
\section{Methodology}
\label{sec:method}
\begin{figure*}[h!]
    \centering
    \includegraphics[width=0.88\textwidth]{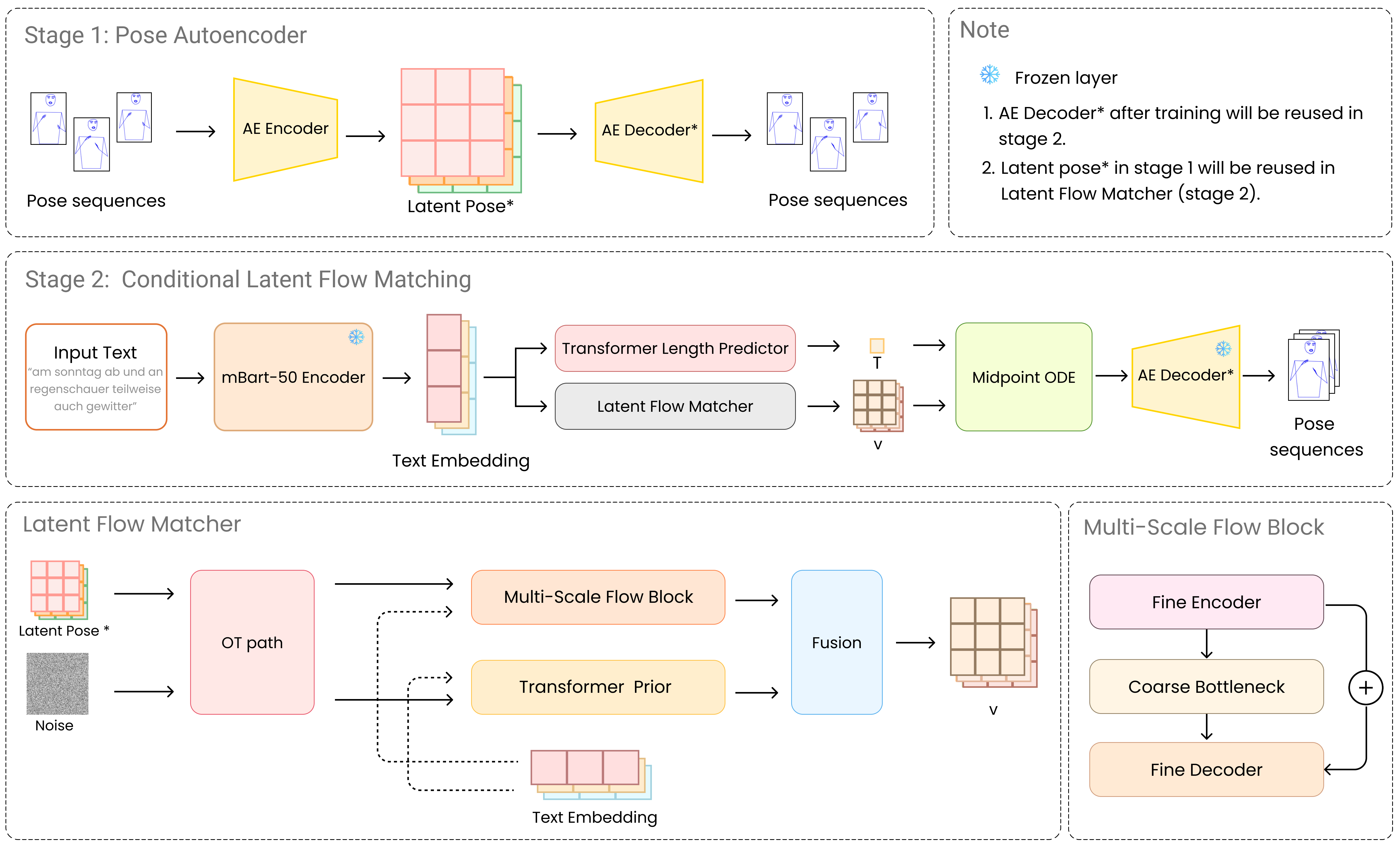}
    \caption{\textbf{Overview of the SignFML framework.}
    \emph{Stage~1 (top):} A Transformer-based pose autoencoder compresses sign skeleton sequences into a compact latent space. The autoencoder is pretrained and frozen during Stage~2 training.
    \emph{Stage~2 (bottom):} A frozen mBART-50 encoder extracts text features that condition both the Length Predictor and the latent flow matching pipeline. The final velocity field combines a coarse Transformer Prior with a residual multi-scale Flow Block through coarse-to-fine velocity decomposition. At inference, a Midpoint ODE solver integrates the velocity field, and the frozen AE decoder maps the resulting latent trajectory back to pose sequences.}
    \label{fig:architecture}
\end{figure*}

\noindent\textbf{Overview.}
We propose SignFML, a gloss-free framework for text-to-sign 
generation that models sign motion as a continuous transformation 
in a learned latent space. Our approach is motivated by two key 
observations: (1) directly modeling high-dimensional pose 
sequences is challenging under limited training data, and 
(2) stable generative modeling requires both global trajectory 
structure and fine-grained local motion to be captured consistently.

To address these challenges, we decompose the problem into two 
stages. First, we learn a compact and structured latent space 
for sign motion using a pose autoencoder, which reduces the 
complexity of the underlying data distribution and provides 
a stable representation for generative modeling. Second, we 
perform conditional generation in this latent space using flow 
matching, which learns a continuous-time velocity field that 
transports samples from a simple prior distribution toward the 
target latent motion distribution. Building upon this formulation, 
SignFML introduces a coarse-to-fine velocity decomposition 
(Section~\ref{sec:dual_vel}) to improve stability during 
ODE-based sampling, together with a semantic alignment objective 
(Section~\ref{sec:slt_loss}) based on a pretrained back-translation 
encoder to preserve linguistic fidelity.

\subsection{Pose Autoencoder} 
\label{sec:stage1} 

We represent each frame of a sign sequence as a $D$-dimensional pose vector $\mathbf{x}_t \in \mathbb{R}^{D}$ capturing body, hand, and facial keypoints (configuration detailed in Section~\ref{sec:dataset_metrics}).
A Transformer-based autoencoder compresses variable-length sequences $\mathbf{X} = (\mathbf{x}_1, \ldots, \mathbf{x}_T) \in \mathbb{R}^{T \times D}$ into a compact latent representation $\mathbf{Z} \in \mathbb{R}^{T \times d}$, where the latent dimension $d = 256$.
The encoder uses 8 Transformer layers with Rotary Position Embeddings (RoPE)~\cite{Su2024}, and the decoder follows a hierarchical architecture that progressively reconstructs body, hand, and facial keypoints; full architectural specifications are provided in the supplementary material.
We train the autoencoder with a part-weighted MSE reconstruction 
loss with higher weights on hands and face to emphasize critical 
articulatory features and a bone-length consistency constraint, 
then freeze it for Stage~2 training.

\subsection{Conditional Latent Flow Matching}
\label{sec:stage2}

Given a spoken language sentence $c$, Stage~2 generates a latent pose trajectory $\mathbf{Z} \in \mathbb{R}^{T \times d}$ conditioned on text. We learn a continuous-time vector field that transports samples from a Gaussian prior $\mathcal{N}(\mathbf{0}, \mathbf{I})$ to the sign motion distribution within the latent space of the frozen autoencoder.

\subsubsection{Flow Matching Formulation}
\label{sec:fm_formulation}

We learn a time-dependent velocity field $v_\theta(\mathbf{z}_t, t, c)$ that defines an ODE transporting noise $\mathbf{z}_0 \sim \mathcal{N}(\mathbf{0}, \mathbf{I})$ to the target latent $\mathbf{z}_1$:
\begin{equation}
    \frac{d\mathbf{z}_t}{dt} = v_\theta(\mathbf{z}_t, t, c), \quad t \in [0, 1].
    \label{eq:ode}
\end{equation}
Following the conditional flow matching framework, we adopt the optimal transport path $\mathbf{z}_t = (1-t)\,\mathbf{z}_0 + t\,\mathbf{z}_1$ with ground-truth velocity $\mathbf{u}_t = \mathbf{z}_1 - \mathbf{z}_0$.
Output diversity arises from the stochastic initial noise $\mathbf{z}_0 \sim \mathcal{N}(\mathbf{0}, \mathbf{I})$; the guidance scale $w_{\text{cfg}}$ at inference (Section~\ref{sec:inference}) using Classifier-Free Guidance~\cite{Ho2022} controls the diversity--fidelity trade-off.

The flow matching objective minimizes the discrepancy between the predicted and target velocity:
\begin{equation}
    \mathcal{L}_{\text{FM}} = \mathbb{E}_{t \sim \mathcal{U}(0,1),\, \mathbf{z}_0 \sim \mathcal{N}(\mathbf{0}, \mathbf{I}),\, \mathbf{z}_1 \sim q(\mathbf{z}_1 \mid c)} \left\| v_\theta(\mathbf{z}_t, t, c) - \mathbf{u}_t \right\|^2.
    \label{eq:fm_loss}
\end{equation}

\subsubsection{Multi-Scale Flow Matching Block}
\label{sec:fm_block}

We parameterize the velocity field $v_\theta$ as a U-Net style~\cite{Ronneberger2015} multi-scale Transformer.
The network projects the noisy latent $\mathbf{z}_t \in \mathbb{R}^{T \times d}$ to hidden dimension $d_h = 512$, then passes it through three components.
First, a fine-level encoder comprises 3 Transformer layers at full resolution with local attention window $w{=}64$.
Second, a coarse-level bottleneck applies $2{\times}$ temporal downsampling via strided convolution with 3 layers and global attention.
Third, a fine-level decoder upsamples the representation, fuses skip connections from the encoder, and uses 3 layers to produce $\hat{\mathbf{v}}_{\text{flow}} \in \mathbb{R}^{T \times d}$.
Each layer uses AdaLN-Zero~\cite{Peebles2023} for timestep conditioning, RoPE~\cite{Su2024} for positional encoding, and cross-attention to text features $\mathbf{H}$ (architectural details in supplementary material).

\subsubsection{Coarse-to-Fine Velocity Decomposition}
\label{sec:dual_vel}

Learning a single velocity field to transport noise to data in one pass places a high burden on the flow matching block. In sign language production, the high temporal correlation of continuous motion means that errors made in early integration steps cascade, potentially degrading the final semantic trajectory. Moreover, the scarcity of paired data ($\sim$8K examples) combined with a per-frame latent dimension of 256 makes learning a globally consistent transport direction from random initialization highly uncertain.
\begin{figure*}[h!]
    \centering
    \begin{minipage}[t]{0.48\textwidth}
        \centering
        \includegraphics[width=\linewidth]{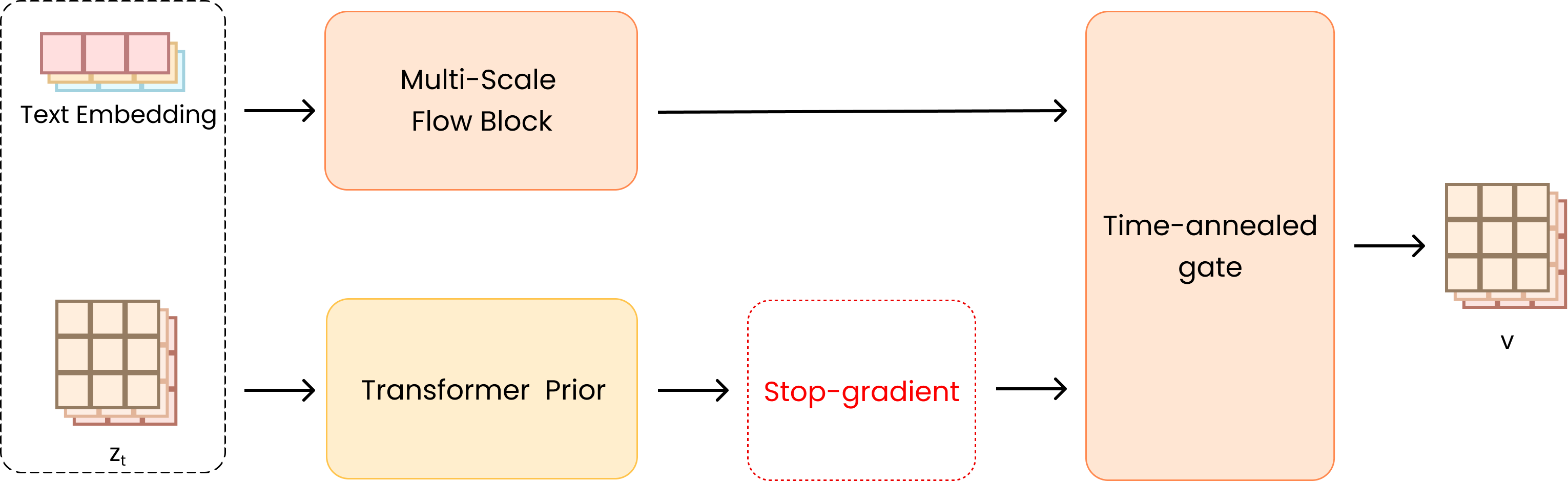}
        \vspace{1mm}
        \centerline{\footnotesize \textbf{(a) Coarse-to-Fine Architecture}}
    \end{minipage}
    \hfill
    \begin{minipage}[t]{0.40\textwidth}
        \centering
        \includegraphics[width=\linewidth]{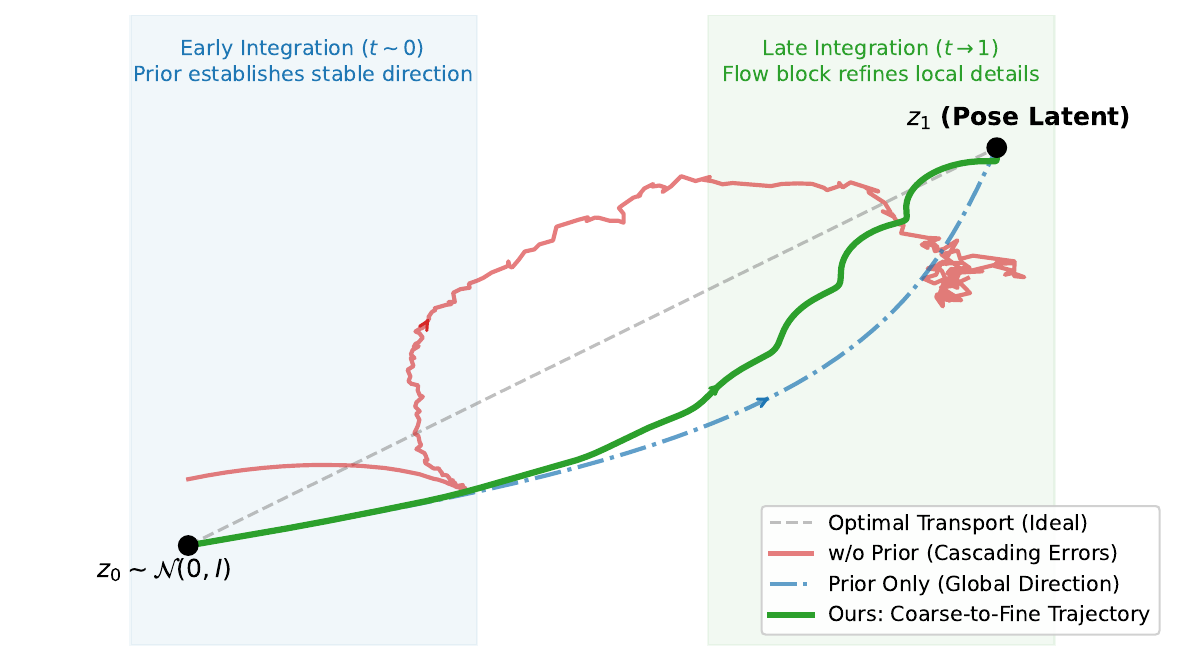}
        \vspace{1mm}
        \centerline{\footnotesize \textbf{(b) Trajectory Intuition}}
    \end{minipage}
    \vspace{2mm}
    \caption{\textbf{Coarse-to-Fine velocity decomposition.} 
    \textbf{(a) Architecture:} The Transformer Prior produces a coarse global velocity, while the Multi-Scale Flow Block produces a residual velocity. The two are combined through a time-annealed gate that progressively reduces the prior's influence. A stop-gradient is applied during training to prevent circular dependency.
    \textbf{(b) Trajectory Intuition:} The 3D plot visualizes the transport path along the time axis $t \in [0,1]$ on the vertical $Z$ axis. The prior provides a stable global direction at early timesteps near $t=0$, while the flow block refines local articulations as the trajectory approaches the data distribution at $t=1$.}
    \label{fig:coarse_to_fine}
\end{figure*}

We address this through a coarse-to-fine velocity decomposition. Intuitively, a lightweight Transformer Prior first learns ``where to go'' by providing a coarse global trajectory estimate, allowing the main Multi-Scale Flow Block to focus entirely on ``how exactly to get there'' by refining the high-frequency local articulations. Unlike classifier guidance~\cite{Dhariwal2021}, which modulates velocity via external-classifier gradients at sampling time, our prior is a learned, time-conditioned velocity field trained jointly with the main flow under a stop-gradient OT target (Eq.~\ref{eq:prior_loss}); the time-annealed coupling $\lambda(t)$ further ensures the prior never interferes with terminal denoising.

The two components are combined via time-annealed guidance:
\begin{equation}
    \mathbf{v}(t) = \hat{\mathbf{v}}_{\text{flow}} + \lambda(t) \cdot \hat{\mathbf{v}}_{\text{prior}},
    \label{eq:dual_vel}
\end{equation}
where $\lambda(t) = \frac{1}{2}(1 - t)$ anneals from $0.5$ at $t{=}0$ to $0$ at $t{=}1$.
We adopt a simple linear schedule for stability and ease of interpretation. We set $\lambda(0) = 0.5$ to provide a balanced contribution between the prior's global guidance and the flow block's local prediction at the noisiest initial integration step, while the zero crossing at $t{=}1$ allows the flow block to operate without prior interference at convergence.
At early steps when $t \approx 0$, the prior dominates and establishes global trajectory direction. As $t \to 1$, $\lambda(t) \to 0$ and the flow block handles fine-grained residual dynamics alone.

Crucially, we apply a stop-gradient to $\hat{\mathbf{v}}_{\text{prior}}$ during joint training. Without this operation, the flow block and the prior would form a circular dependency, which may lead to degenerate solutions or unstable optimization. The stop-gradient ensures the flow block explicitly learns the residual target $\mathbf{u}_t - \lambda(t) \cdot \text{sg}(\hat{\mathbf{v}}_{\text{prior}})$, while the prior is trained independently with:
\begin{equation}
    \mathcal{L}_{\text{prior}} = \left\| \hat{\mathbf{v}}_{\text{prior}} - \text{sg}(\mathbf{u}_t) \right\|^2.
    \label{eq:prior_loss}
\end{equation}
The ablation results confirm the necessity of this design choice: removing the coarse-to-fine decomposition degrades BLEU-4 by $1.75$ points (from $12.58$ to $10.83$) and increases the DTW-MJE motion error by $14.0\%$ (Table~\ref{tab:ablation_components}).

\subsubsection{Length Prediction}
\label{sec:conditioning}

For non-autoregressive generation, we predict the output sequence length using a lightweight Transformer Length Predictor.
A 2-layer Transformer with attention pooling aggregates token-level representations into a single vector, which an MLP head maps to a log-space duration estimate $\hat{l}$.
The predicted frame count is $\hat{N} = \lfloor \exp(\hat{l}) \rceil$, trained with smooth-$\ell_1$ loss $\mathcal{L}_{\text{len}} = \text{SmoothL1}(\hat{l},\, \log N)$.
See supplementary material for details.

\subsection{SLT Perceptual Loss}
\label{sec:slt_loss}

A key limitation of coordinate-level losses such as MSE and smooth $\ell_1$ is their inability to assess whether generated motion conveys the correct linguistic meaning, since a sequence can be spatially accurate yet semantically incorrect.
We introduce the SLT Perceptual Loss, a cross-modal supervision signal that constrains generated motion in the feature space of a pretrained back-translation encoder.
Inspired by perceptual losses in image synthesis, which match deep features rather than pixel values, our approach matches \emph{translation-level} features between generated and ground-truth sign sequences.
A frozen SLT encoder $\mathcal{E}_{\text{slt}}$, specifically the encoder of the Sign Language Transformer~\cite{Camgoz2020} pretrained for sign-to-text back-translation on PHOENIX-2014T, serves as a semantic feature extractor.
Although the SLT encoder is trained on real pose sequences, its features primarily encode high-level linguistic content that is largely invariant to low-level spatial variations. In practice, this property makes $\mathcal{E}_{\text{slt}}$ a reliable supervisory signal for generated poses throughout Stage~2.
Given the predicted clean pose $\hat{\mathbf{x}}_1$ obtained by decoding the one-step prediction $\hat{\mathbf{z}}_1 = \mathbf{z}_t + (1 - t) \cdot v_\theta(\mathbf{z}_t, t, c)$ and the ground-truth pose $\mathbf{x}_1$, the loss is computed as:
\begin{equation}
    \mathcal{L}_{\text{SLT}} = \left\| \mathcal{E}_{\text{slt}}(\hat{\mathbf{x}}_1) - \mathcal{E}_{\text{slt}}(\mathbf{x}_1) \right\|_2^2.
    \label{eq:slt_loss}
\end{equation}

Computing this loss requires a forward pass through the frozen autoencoder decoder 
and the frozen SLT encoder for each training sample.
In practice, predictions at small $t$ lie far from the data manifold, 
as the flow has not yet converged toward a coherent pose sequence; 
the resulting noisy reconstructions produce semantically unreliable SLT features 
that would introduce harmful gradients rather than meaningful supervision.
We therefore apply $\mathcal{L}_{\text{SLT}}$ only when $t > \tau_{\text{SLT}}$, 
restricting supervision to timesteps where the one-step prediction $\hat{\mathbf{x}}_1$ 
is sufficiently close to the data manifold to yield stable semantic features.
Following this rationale, we set $\tau_{\text{SLT}} = 0.3$, which excludes the noisiest 
early-stage predictions while retaining approximately $70\%$ of sampled timesteps 
for SLT supervision.

Since both the decoder and SLT encoder are frozen and require no gradient computation 
through their parameters, the overhead remains modest relative to the full backward 
pass through the flow matching block.

\subsection{Loss Formulation}
\label{sec:training}

The complete Stage~2 training objective combines flow learning, motion regularization, and semantic alignment into a single combined loss:
\begin{equation}
    \mathcal{L} = \underbrace{\mathcal{L}_{\text{FM}} + w_p\, \mathcal{L}_{\text{prior}} + w_l\, \mathcal{L}_{\text{len}} + w_x\, \mathcal{L}_{\text{pose}} + w_v\, \mathcal{L}_{\text{vel}}}_{\text{Flow \& Motion Regularization}} \;\; + \underbrace{w_s\, \mathcal{L}_{\text{SLT}}}_{\text{Semantic Alignment}}
    \label{eq:total_loss}
\end{equation}

The primary learning objective is governed by the flow matching loss (Equation~\ref{eq:fm_loss}) and the independent prior loss (Equation~\ref{eq:prior_loss}).
To encourage physical realism, we introduce motion regularization terms: $\mathcal{L}_{\text{pose}}$ for reconstruction guidance and $\mathcal{L}_{\text{vel}}$ for temporal smoothness acting on first-order finite differences. Sequence length is supervised via $\mathcal{L}_{\text{len}}$. Finally, to preserve linguistic meaning during the flow matching process, we apply the SLT Perceptual Loss (Equation~\ref{eq:slt_loss}) as a continuous semantic constraint.

Loss hyperparameters and further implementation details are provided in Section~\ref{sec:implementation}.

\subsection{Inference}
\label{sec:inference}

At inference time, given a text input $c$, SignFML first predicts the output sequence length $\hat{N}$ via the Transformer Length Predictor, then generates a latent trajectory by integrating the learned velocity field with a midpoint ODE solver (a second-order Runge--Kutta scheme) over $S = 50$ steps:
\begin{align}
    \mathbf{z}_{\mathrm{mid}} &= \mathbf{z}_t + \tilde{\mathbf{v}}(\mathbf{z}_t,\, t,\, c) \cdot \tfrac{\Delta t}{2}, \label{eq:midpoint_half}\\
    \mathbf{z}_{t+\Delta t}   &= \mathbf{z}_t + \tilde{\mathbf{v}}\!\left(\mathbf{z}_{\mathrm{mid}},\, t + \tfrac{\Delta t}{2},\, c\right) \cdot \Delta t, \quad \Delta t = \tfrac{1}{S}, \label{eq:midpoint_full}
\end{align}
where $\tilde{\mathbf{v}}$ denotes the guided velocity incorporating both the coarse-to-fine velocity decomposition (Equation~\ref{eq:dual_vel}) and Classifier-Free Guidance.

While the coarse-to-fine decomposition operates throughout both training and inference to stabilize transport, CFG is applied exclusively at inference. The guided velocity $\tilde{\mathbf{v}}$ is computed as:
\begin{equation}
    \tilde{\mathbf{v}} = \mathbf{v}(\mathbf{z}_t, t, \varnothing) + w_{\text{cfg}}(t) \cdot \bigl(\mathbf{v}(\mathbf{z}_t, t, c) - \mathbf{v}(\mathbf{z}_t, t, \varnothing)\bigr),
    \label{eq:cfg}
\end{equation}
where $w_{\text{cfg}}(t) = w \cdot (1 - t)^{0.5}$ is a time-decaying guidance scale and $\varnothing$ denotes a null text condition obtained by zeroing the text features.

The frozen autoencoder decoder then maps $\mathbf{z}_1$ to the final sign pose sequence $\hat{\mathbf{X}} \in \mathbb{R}^{\hat{N} \times D}$.
The midpoint scheme provides a favorable trade-off between 
accuracy and efficiency for Flow Matching with optimal-transport 
coupling~\cite{Lipman2022,Liu2023}, whose near-straight transport 
trajectories make second-order solvers effective in practice and 
reduce the reliance on higher-order samplers such as DPM-Solver++ 
commonly used in diffusion models.
\section{Experiments}
\label{sec:experiments}

\subsection{Dataset and Evaluation Metrics}
\label{sec:dataset_metrics}

\noindent\textbf{Dataset and Skeleton.} We evaluate our model on PHOENIX-2014T~\cite{Camgoz2018}, which comprises 8{,}257 German Sign Language sequences split into 7{,}096 training, 519 development, and 642 test samples. Each frame is represented as a 534-dimensional vector lifted to 3D from 178 skeletal keypoints, including 8 body, 42 hand, and 128 facial joints. All skeletons are normalized such that the neck remains at the coordinate origin.

\noindent\textbf{Evaluation Protocol.} Following the SLRTP 2025 standard~\cite{Walsh2025SLRTP}, we report both text-based and pose-based metrics. Text-based performance is evaluated via BLEU-4~\cite{Papineni2002}, ROUGE-L~\cite{Lin2004}, ChrF~\cite{Popovic2015}, and WER~\cite{Levenshtein1966} by passing generated skeletal sequences through a frozen Sign Language Transformer~\cite{Camgoz2020} acting as a back-translation evaluator.
Spatial accuracy is measured via DTW-MJE~\cite{Sakoe1978}, while motion expressiveness is evaluated using \emph{Total Distance} (TD) as defined in the SLRTP 2025 protocol~\cite{Walsh2025SLRTP}. TD calculates the cumulative trajectory of the wrists, normalized by the ground truth. An optimal score of $1.0$ indicates perfectly matched expressiveness; values approaching $0$ signify lazy-motion collapse, whereas values above $1.0$ indicate jittery over-articulation.

\subsection{Implementation Details}
\label{sec:implementation}

\noindent\textbf{Architecture.} Stage~1 employs an 8-layer Transformer encoder and a 10-layer hierarchical decoder to compress 534-D poses into a $d{=}256$ latent space. Stage~2 utilizes a 9-layer Multi-Scale Flow Block (U-Net: 3 fine-encoder + 3 coarse-bottleneck + 3 fine-decoder) and a 4-layer Transformer Prior ($d_h{=}512$, 8 heads), with text features extracted from a frozen mBART-50 Large encoder~\cite{Tang2021}. Sequence length is predicted via a 2-layer Transformer Length Predictor.

\noindent\textbf{Stage~1 Ceiling and Length Calibration.} The frozen autoencoder achieves near-lossless reconstruction (DTW-MJE $= 0.0024$), confirming that Stage~1 latent compression is not the performance bottleneck. Because the predicted sequence length conditions every downstream metric, we report Length Predictor accuracy directly in the main text. It estimates target duration with a Pearson correlation of $r{=}0.85$ and a mean absolute error of $16.2$ frames against ground-truth lengths, confirming that the reported gains stem from the generative model rather than from length-estimation artefacts. Further diagnostics for both components are provided in the supplementary material.

\noindent\textbf{Training.} We use AdamW~\cite{Loshchilov2019} with a base learning rate of 0.0001, weight decay $0.02$, batch size 32, and EMA decay $0.999$. Loss weights in Eq.~\ref{eq:total_loss} are set to $w_p{=}0.5$, $w_s{=}3.0$, $w_x{=}5.0$, $w_v{=}1.0$, and $w_l{=}1.5$, with the SLT perceptual loss activated when $t > 0.3$.

\noindent\textbf{Inference.} Sampling is performed using a midpoint ODE solver with $S=50$ steps (100 NFEs). We employ Classifier-Free Guidance with $w=6.0$ using a time-decay schedule (Eq.~\ref{eq:cfg}) and apply Gaussian smoothing ($\sigma{=}1.2$) to the final decoded poses. All experiments are conducted on a single NVIDIA A100 80GB GPU.

\subsection{Results and Analysis}
\label{sec:overall_performance}
\begin{sloppypar}
Table~\ref{tab:sota} compares SignFML against published methods and top SLRTP 2025 submissions~\cite{Walsh2025SLRTP} on PHOENIX-2014T. SignFML achieves the best results among gloss-free methods across most metrics, with the most substantial improvement in WER. Compared to the strongest gloss-free baseline, ILRSLP-KL~\cite{Kiziltepe2025}, SignFML shows a clear gain in BLEU-4, rising from $11.37$ to $12.58$. Even against the strongest overall baseline, the gloss-conditioned USTC-MoE entry~\cite{Walsh2025SLRTP}, our model achieves a superior BLEU-4 of $12.58$ versus $12.06$, while reducing WER from $93.49$ to $81.51$. Notably, SignFML's sequences reach a lower WER than the ground-truth reference's WER of $85.77$ under the same back-translation evaluator. We do not claim that our generated sequences are semantically superior to human signing. This phenomenon likely reflects evaluator preference toward canonicalized articulations rather than genuinely superior semantic quality, as our generative model converges to normalized motions that omit signer-specific variations present in raw human annotations~\cite{Camgoz2018}.
\end{sloppypar}

\begin{table}[h!]
\centering
\scriptsize
\setlength{\tabcolsep}{1.0pt}
\renewcommand{\arraystretch}{0.9}

\begin{tabular}{|>{\raggedright\arraybackslash}p{0.30\textwidth}|c|c|c|c|c|c|c|c|c|c|}
\hline
\textbf{Models} & \textbf{Gloss} & \textbf{B-1$\uparrow$} & \textbf{B-2$\uparrow$} & \textbf{B-3$\uparrow$} & \textbf{B-4$\uparrow$} & \textbf{chrF$\uparrow$} & \textbf{ROUGE$\uparrow$} & \textbf{WER$\downarrow$} & \textbf{DTW-MJE$\downarrow$} & \textbf{Dist($\rightarrow 1$)} \\
\hline
Ground Truth & - & 34.40 & 22.04 & 16.09 & 12.78 & 34.59 & 35.20 & 85.77 & 0.0000 & 1.000 \\
\hline
\multicolumn{11}{|l|}{\textbf{Autoregressive Approaches}} \\
\hline
PT Base~\cite{Saunders2021} & \checkmark & 6.27 & 3.33 & 2.14 & 1.59 & 9.50 & 14.52 & - & 0.1970 & - \\

PT FP\&GN~\cite{Saunders2021} & \checkmark & 11.45 & 7.08 & 5.08 & 4.04 & 14.52 & 19.09 & - & 0.1910 & - \\

G2P-MP~\cite{Xie2024} & \checkmark & 15.43 & 10.69 & 8.26 & 6.98 & - & - & - & 0.1460 & - \\

G2P-DDM~\cite{Xie2024} & \checkmark & 16.11 & 11.37 & 9.22 & 7.50 & - & - & - & 0.1160 & - \\

SignVQNet~\cite{Hwang2024} & \ding{53} & - & - & - & 6.88 & - & - & - & 0.2990 & - \\

Stitching T2P (Continuous)~\cite{Walsh2024} & \ding{53} & 25.14 & 13.54 & 8.98 & 6.67 & 26.49 & 29.50 & - & 0.5720 & - \\

GCDM~\cite{GCDM2024} & \checkmark & 22.03 & 14.21 & 10.16 & 7.91 & - & 23.20 & - & - & - \\
\hline
\multicolumn{11}{|l|}{\textbf{Non-Autoregressive Approaches}} \\
\hline
NSLP-G~\cite{Hwang2024} & \ding{53}& - & - & - & 5.56 & - & - & - & 0.6380 & - \\

NSLP-G w/o Finetuning~\cite{Hwang2024} & \ding{53} & - & - & - & 4.41 & - & - & - & 0.6460 & - \\

NAT-AT~\cite{Huang2021} & \checkmark & 14.26 & 9.93 & 7.11 & 5.53 & - & 18.72 & - & 0.1770 & - \\

NAT-EA~\cite{Huang2021} & \checkmark & 15.12 & 10.45 & 7.99 & 6.66 & - & 19.43 & - & 0.1460 & - \\

NSVQ+Non-Autoreg. Decoding~\cite{DataDriven2024} & \ding{53} & 27.74 & 16.36 & 11.75 & 9.20 & - & 27.93 & - & 0.1050 & - \\

DARSLP~\cite{Tasyurek2025} $^\dagger$ & \ding{53} & 28.91 & 16.45 & 11.52 & 8.86 & 28.84 & 28.50 & - & 0.0430 & - \\

DARSLP-KL~\cite{Tasyurek2025} $^\dagger$ & \ding{53} & 32.33 & 19.84 & 14.07 & 10.90 & 32.00 & 31.80 & - & \underline{0.0390} & - \\

ILRSLP~\cite{Kiziltepe2025} $^\dagger$& \ding{53} & 30.86 & 18.27 & 12.48 & 9.30 & 30.73 & 30.70 & - & \textbf{0.0370} & - \\

ILRSLP-KL~\cite{Kiziltepe2025} $^\dagger$ & \ding{53} & 32.72 & 20.69 & 14.78 & 11.37 & 34.18 & 34.10 & - & \textbf{0.0370} & - \\
\hline
\multicolumn{11}{|l|}{\textbf{SLRTP 2025 Challenge}~\cite{Walsh2025SLRTP} $^\dagger$} \\
\hline
Progressive Transformer~\cite{Saunders2020} & \ding{53} & 22.17 & 10.71 & 7.09 & 5.43 & 24.13 & 21.98 & 101.45 & 0.0418 & 0.257 \\

Team 3 (Hacettepe)  & \ding{53} & 30.44 & 17.75 & 12.42 & 9.59 & 29.70 & 30.64 & \underline{88.88} & 0.0423 & \underline{0.798} \\

Team 2 (hfut-lmc) & \ding{53} & 16.96 & 6.56 & 3.38 & 2.05 & 25.88 & 19.77 & 147.85 &  0.0403 & 2.512 \\

Team 1 (USTC-MoE)  & \checkmark & \textbf{34.85} & \underline{21.96} & \underline{15.65} & \underline{12.06} & \textbf{36.83} & \underline{36.59} & 93.49 & 0.0448 & 1.631 \\

\textbf{SignFML (Ours)} $^\dagger$ & \ding{53} & \underline{34.72} & \textbf{22.39} & \textbf{16.05} & \textbf{12.58} & \underline{34.28} & \textbf{36.65} & \textbf{81.51} & 0.0434 & \textbf{0.886} \\
\hline
\end{tabular}
\vspace{5pt}
\caption{Experimental results on the RWTH-PHOENIX-Weather-2014T dataset. $\uparrow$: higher is better; $\downarrow$: lower is better. For the \textit{Dist} column, the closer to $1.000$ (Ground Truth) the better. The WER for the Ground Truth row reflects the back-translation error on real human poses. $^\dagger$: results obtained under the SLRTP 2025 standard evaluation protocol. \textbf{Bold} indicates the best result and \underline{underline} indicates the second-best result in each column.}
\label{tab:sota}
\end{table}

Table~\ref{tab:sota} also reveals a semantic--spatial trade-off: SignFML attains the lowest WER among gloss-free methods but a DTW-MJE of $0.0434$, trailing iterative-refinement methods such as ILRSLP-KL ($0.0370$) that optimise coordinate-level alignment at the expense of motion diversity. Crucially, our Total Distance of $0.886$ is the closest to the optimal $1.0$ among methods reporting it, confirming that SignFML preserves natural signing dynamics and that structural distance metrics alone do not fully capture communicative effectiveness.

\begin{figure}[h!]  
  \centering
  \includegraphics[width=0.54\linewidth]{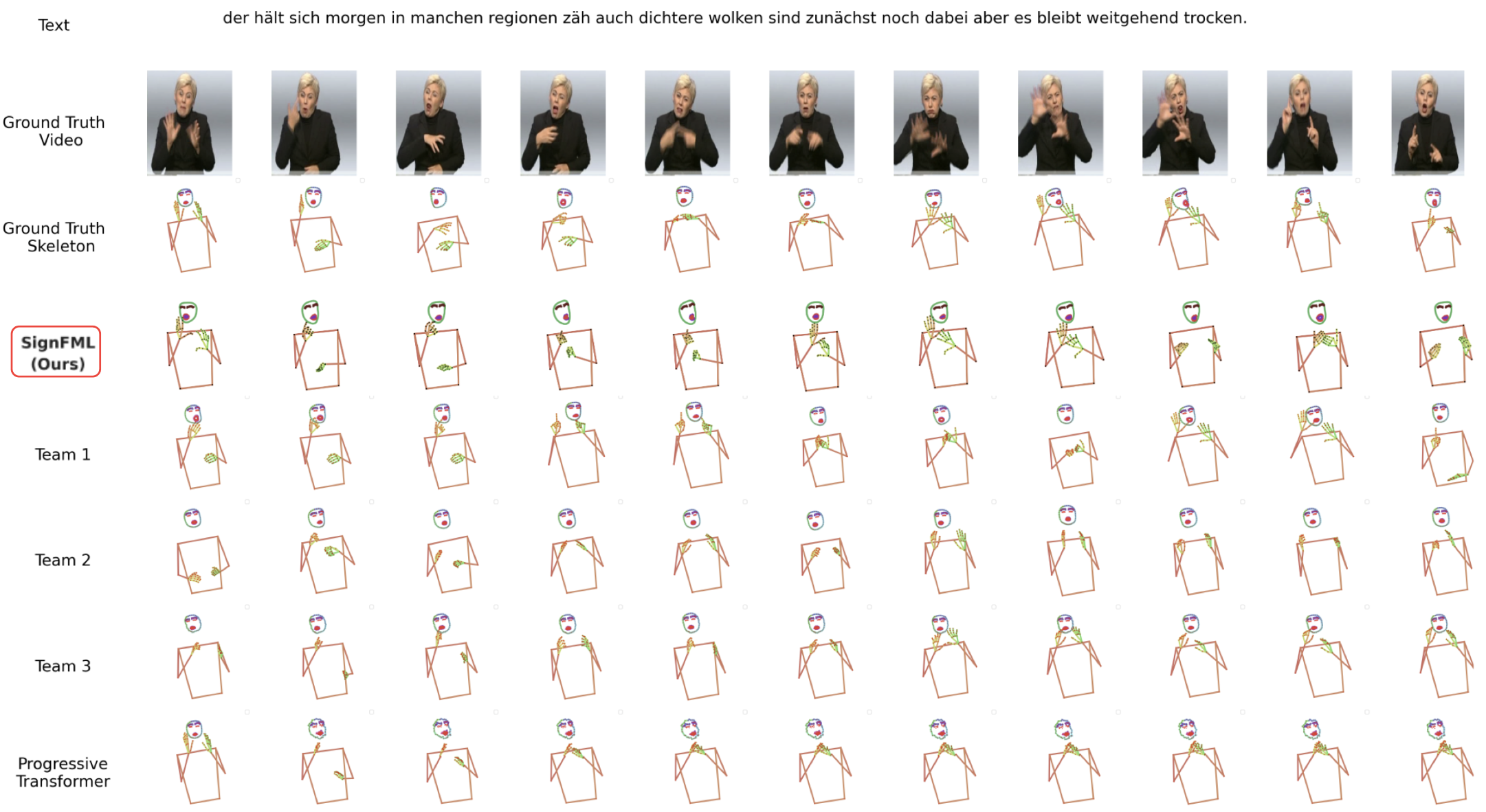}
  \caption{Qualitative comparison on PHOENIX-2014T. SignFML reduces motion 
  collapse and produces more complete articulations compared to SLRTP challenge 
  teams.}
  \label{fig:qualitative_slrtp}
\end{figure}

\subsection{Qualitative Analysis}
\label{sec:qualitative}

\begin{figure}[h!]
  \centering
  \begin{minipage}{0.43\linewidth}
    \centering
    \includegraphics[width=\linewidth]{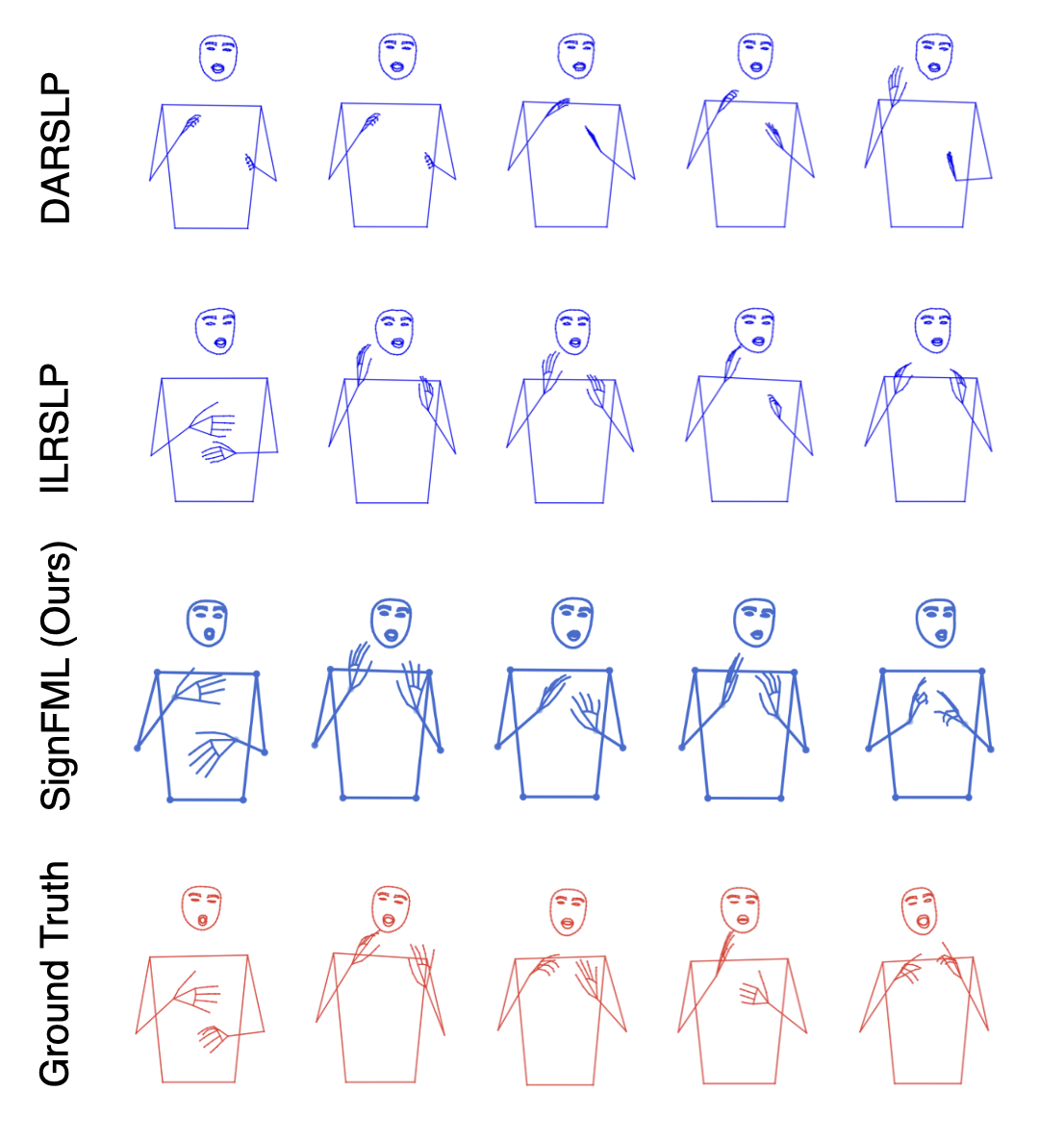}
  \end{minipage}
  \hfill
  \begin{minipage}{0.43\linewidth}
    \centering
    \includegraphics[width=\linewidth]{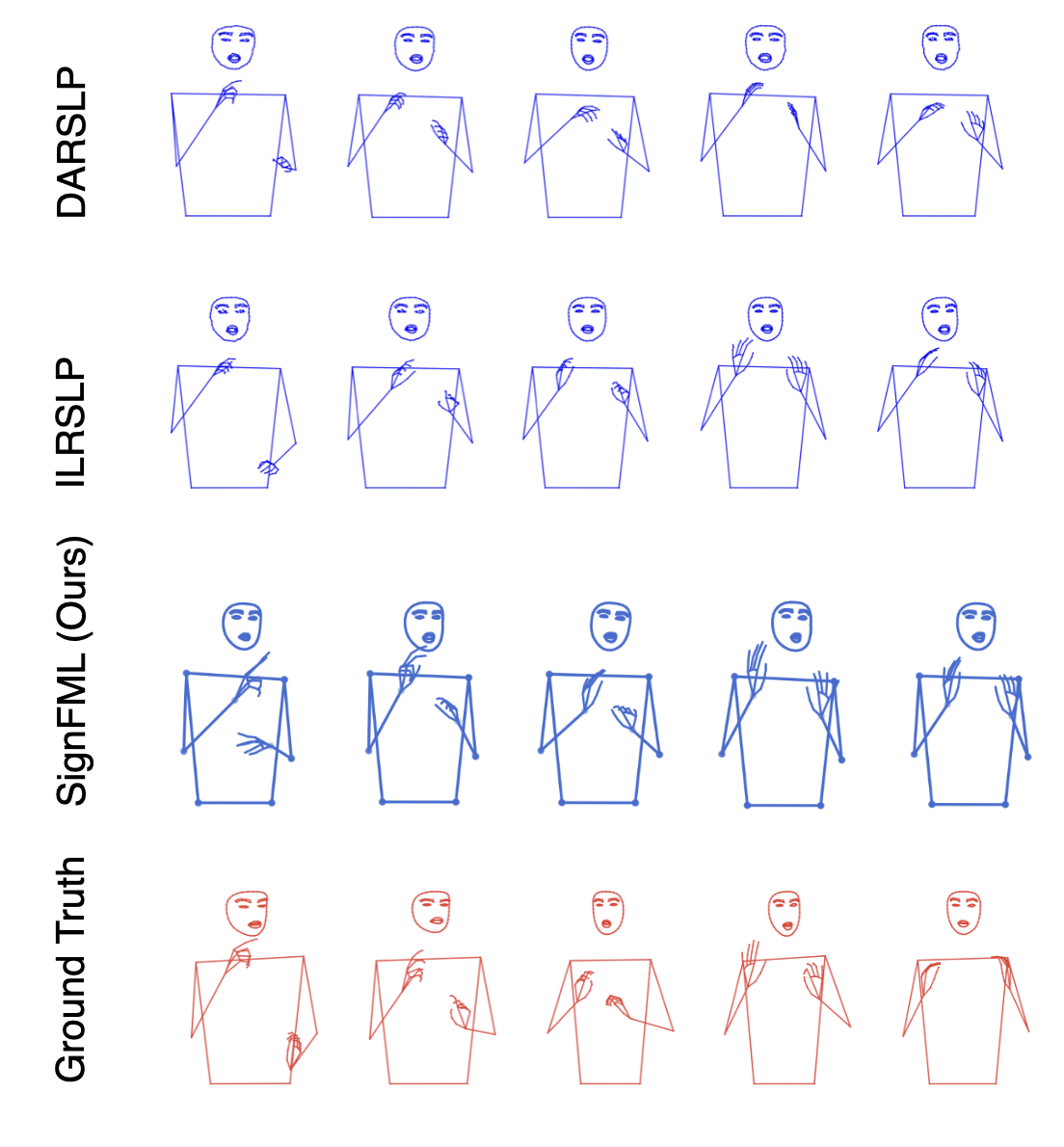}
  \end{minipage}
  \caption{Visual comparison of generated sign pose sequences. SignFML
  demonstrates superior handshape clarity and articulation depth compared to
  DARSLP and ILRSLP.}
  \label{fig:qualitative_sota}
\end{figure}

Figure~\ref{fig:qualitative_slrtp} shows frame-by-frame comparisons against ground truth and top SLRTP 2025 teams. While Progressive Transformer and Team 3 show restricted arm extensions and Team 2 shows jittery trajectories, SignFML produces more complete, amplitude-accurate articulations and addresses the lazy-motion collapse common in baselines. Even against the gloss-conditioned Team 1, our gloss-free model maintains expressive dynamics grounded in the ground-truth targets.

\begin{sloppypar}
Figure~\ref{fig:qualitative_sota} compares SignFML with the strongest gloss-free baselines, DARSLP~\cite{Tasyurek2025} and ILRSLP~\cite{Kiziltepe2025}. SignFML preserves both manual and non-manual articulations, such as complex finger movements and facial expressions that regression baselines often blur, since the structured latent space retains fine-grained temporal detail lost to mean-oriented averaging, yielding signs that are linguistically accurate and visually sharp.
\end{sloppypar}

\noindent\textbf{Manual Readability Assessment.}
As a proxy for a full perceptual study, we manually inspected generated sequences against their gloss-level semantics. Across a sample of test sentences, key lexical signs (weather terms, numerals, directional markers) appear in the correct order with distinguishable handshapes matching the reference glosses, and sign boundaries stay clear rather than being blurred by the temporal averaging typical of regression baselines (Fig.~\ref{fig:qualitative_sota}). A controlled comprehension study with Deaf signers remains the gold standard and is left to future work (Section~\ref{sec:limitations}).

\subsection{Ablation Studies}
\label{sec:ablation}

\noindent\textbf{Setup.}
We evaluate each design component on the PHOENIX-2014T test set. As shown in 
Table~\ref{tab:ablation_components}, the SLT Loss and the latent-space modeling 
are the primary drivers of the WER improvement.

\begin{table}[h!]
  \centering
  \begin{minipage}[t]{0.62\linewidth}
    \centering
    \footnotesize
    \setlength{\tabcolsep}{2pt}
    \vspace{0pt}
    \begin{tabular}[t]{l ccccc}
      \toprule
      Setting & B-4$\uparrow$ & ROUGE$\uparrow$ & ChrF$\uparrow$ & WER$\downarrow$ & DTW-MJE$\downarrow$ \\
      \midrule
      SignFML (Full) & \underline{\textbf{12.58}} & \underline{\textbf{36.65}} & \underline{\textbf{34.28}} & \underline{\textbf{81.51}} & \underline{\textbf{0.0434}} \\
      \midrule
      w/o Multi-Scale & 10.00 & 30.89 & 30.48 & 91.55 & 0.0481 \\
      w/o Latent (Raw) & 9.00 & 30.65 & 29.98 & 90.54 & 0.0508 \\
      w/o C2F Prior & 10.83 & 35.43 & 33.59 & 84.20 & 0.0495 \\
      w/o SLT Loss & 6.89 & 25.63 & 26.61 & 94.81 & 0.0461 \\
      \bottomrule
    \end{tabular}
  \end{minipage}
  \hfill
  \begin{minipage}[t]{0.35\linewidth}
    \centering
    \footnotesize
    \setlength{\tabcolsep}{3pt}
    \vspace{0pt}
    \begin{tabular}[t]{c c c c}
      \toprule
      $w_{\text{cfg}}$ & \textbf{B-4$\uparrow$} & \textbf{ROUGE$\uparrow$} & \textbf{DTW$\downarrow$} \\
      \midrule
      0.0          & 4.59           & 21.33           & 0.0445 \\
      2.0          & 11.75          & 34.73           & 0.0442 \\
      4.0          & 12.55          & 36.30           & 0.0441 \\
      \underline{\textbf{6.0}} & \underline{\textbf{12.58}} & \underline{\textbf{36.65}}  & \underline{\textbf{0.0434}} \\
      8.0          & 12.28          & 36.74           & 0.0438 \\
      \bottomrule
    \end{tabular}
  \end{minipage}

  \vspace{0.5em}

  \begin{minipage}[t]{0.62\linewidth}
    \caption{Component ablation on PHOENIX-2014T.}
    \label{tab:ablation_components}
  \end{minipage}
  \hfill
  \begin{minipage}[t]{0.35\linewidth}
    \caption{CFG scale sensitivity.}
    \label{tab:ablation_cfg}
  \end{minipage}
\end{table}

\noindent\textbf{The Role of SLT Loss.}
Removing the SLT perceptual loss causes the largest performance drop, with BLEU-4 falling from 12.58 to 6.89, a reduction of 45\%. This confirms that coordinate-level supervision alone is insufficient and that semantic constraints are essential for generated poses to be recognizable by downstream translators.

\noindent\textbf{Latent Space vs.\ Raw Pose.}
Generating directly in the 534-dimensional raw pose space yields notably weaker results, with BLEU-4 falling to 9.00 and WER rising to 90.54. The latent space acts as a semantic filter, reducing high-frequency kinematic noise and allowing the flow matching objective to focus on linguistically meaningful motion.

\noindent\textbf{Multi-Scale Architecture.}
Replacing the multi-scale velocity network with a single-scale Transformer drops BLEU-4 from 12.58 to 10.00 and increases WER by 10.04 points. This confirms that hierarchical temporal modeling is essential for capturing both global motion structure and fine-grained local articulations within the same architecture.

\noindent\textbf{Coarse-to-Fine Prior.}
Removing the Transformer Prior (relying solely on the Multi-Scale Flow Block) reduces BLEU-4 by 1.75 points to 10.83, validating that the prior's global directional guidance stabilizes early ODE integration and reduces error accumulation during sampling.

\noindent\textbf{Sensitivity to Classifier-Free Guidance Scale.}
Table~\ref{tab:ablation_cfg} presents the effect of the guidance scale $w_{\text{cfg}}$ on generation quality, holding the smoothing factor fixed at $\sigma = 1.2$. The results confirm that $w_{\text{cfg}} = 6.0$ yields the best BLEU-4 and DTW-MJE scores. Without guidance ($w_{\text{cfg}} = 0.0$), the model collapses to an unconditional prior, performing poorly.

\noindent\textbf{Sensitivity to Gaussian Smoothing.}
The final decoded poses are lightly smoothed with a Gaussian filter ($\sigma{=}1.2$). To confirm that this post-processing step is not a hidden confound, we sweep $\sigma \in \{0, 0.6, 1.2, 1.8, 2.0\}$: BLEU-4 varies by less than $0.2$ points across the entire range while DTW-MJE improves monotonically, so the reported performance is essentially insensitive to this choice. We therefore adopt $\sigma{=}1.2$ as a stable operating point rather than a value tuned to maximise any single metric; the complete sweep is reported in the supplementary material.

\subsection{Efficiency}
\label{sec:efficiency} 

Regression-based methods such as DARSLP~\cite{Tasyurek2025} and ILRSLP~\cite{Kiziltepe2025} generate in a single forward pass but cannot model the one-to-many distribution of sign language. SignFML uses a midpoint ODE solver with 50 steps (100 NFEs; 2 velocity evaluations per step), roughly $10\times$ fewer than diffusion baselines, while avoiding lazy-motion collapse. On a single NVIDIA A100 80GB GPU, generating a $\sim$100-frame sequence takes about 8 seconds end-to-end versus roughly 80 seconds for equivalent diffusion baselines, making the model suitable for interactive deployment.

\begin{figure}[h!]
  \centering
  \includegraphics[width=0.5\linewidth]{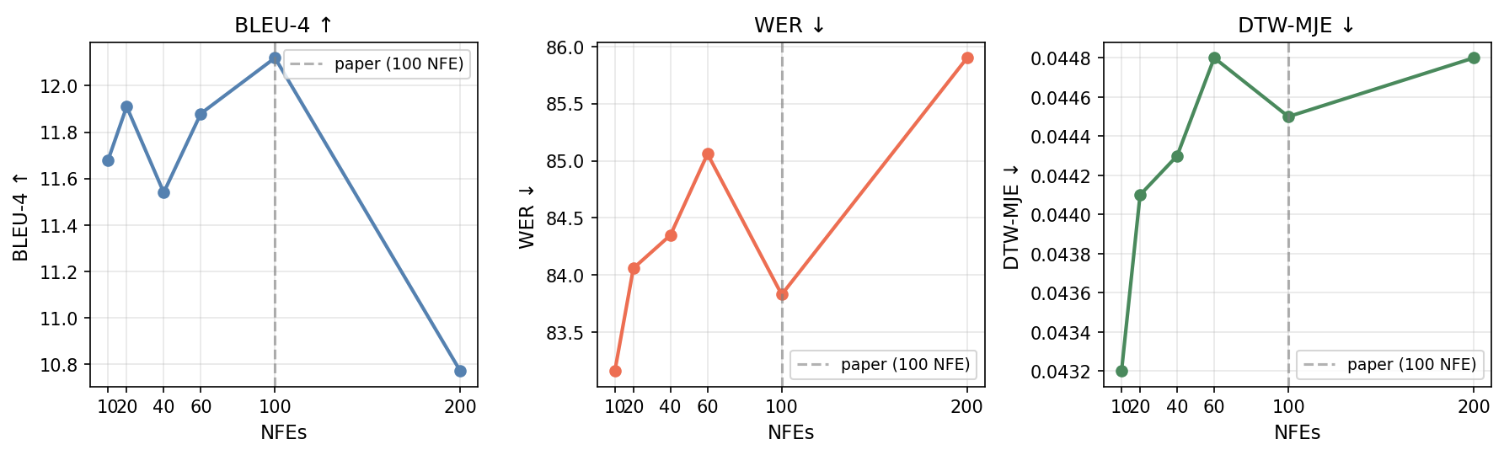}
  \caption{\textbf{NFE vs. Quality Tradeoff.} SignFML maintains stable quality across a wide range of sampling steps. Even at 10 NFEs, the model preserves over 95\% of the BLEU-4 performance achieved at 100 NFEs within the same sweep configuration, demonstrating robustness to aggressive step reduction compared to iterative diffusion models.}
  \label{fig:nfe_sweep}
\end{figure}

\noindent\textbf{Sampling Efficiency.}
As shown in Fig.~\ref{fig:nfe_sweep}, SignFML is robust to the number of sampling steps: even at $S=5$ (10 NFEs) it retains BLEU-4 $11.68$ (over 95\% of the 100-NFE performance) with WER $83.16$ and DTW-MJE $0.0432$. Aggressive step reduction thus incurs only marginal degradation, enabling large inference speedups without retraining or distillation, whereas diffusion baselines require far more iterations to preserve structural and linguistic integrity.

\subsection{Cross-Evaluator Robustness}
\label{sec:cross_eval}

Because the SLT Perceptual Loss (Section~\ref{sec:slt_loss}) and the standard SLRTP back-translation evaluator are built on the \emph{same} frozen Sign Language Transformer checkpoint, one may ask whether our automatic semantic gains reflect feature-space exploitation of that particular evaluator rather than genuine improvement. We emphasise that this evaluator is frozen throughout training, so no gradient flows into it, analogous to widely used frozen perceptual losses such as VGG or LPIPS~\cite{Johnson2016}. To test the concern directly, we re-score SignFML and the ground-truth reference under two additional, independently trained back-translation evaluators: SLT$_{\text{ind}}$, from the same Transformer family but with a different random seed ($142$ vs.\ $42$) and larger capacity ($4$-layer, $d{=}384$ vs.\ $3$-layer, $d{=}256$); and SLT$_{\text{rnn}}$, an \emph{architecturally distinct} bidirectional LSTM with Luong attention that contains no self-attention component. The three evaluators are thus disjoint in initialisation, capacity, and, for SLT$_{\text{rnn}}$, architecture.

\begin{table}[h!]
\centering
\scriptsize
\setlength{\tabcolsep}{5pt}
\renewcommand{\arraystretch}{0.95}
\begin{tabular}{|l|c|c|c|c|}
\hline
\textbf{Evaluator} & \textbf{BLEU-4$\uparrow$} & \textbf{WER$\downarrow$} & \textbf{ChrF$\uparrow$} & \textbf{ROUGE$\uparrow$} \\
\hline
\multicolumn{5}{|l|}{\textit{SignFML (Ours)}} \\
\hline
SLT$_{\text{orig}}$ (SLRTP standard)        & 12.58 & 81.51 & 34.28 & 36.65 \\
SLT$_{\text{ind}}$ (independent Transformer) & 12.96 & 80.64 & 34.41 & 37.93 \\
SLT$_{\text{rnn}}$ (independent BiLSTM)       & 12.42 & 82.85 & 33.65 & 37.56 \\
\hline
\multicolumn{5}{|l|}{\textit{Ground-Truth Reference}} \\
\hline
SLT$_{\text{orig}}$ (SLRTP standard)        & 12.78 & 85.77 & 34.59 & 35.20 \\
SLT$_{\text{ind}}$ (independent Transformer) & 13.88 & 81.52 & 34.81 & 38.62 \\
SLT$_{\text{rnn}}$ (independent BiLSTM)       & 14.45 & 82.81 & 37.46 & 40.05 \\
\hline
\end{tabular}
\vspace{4pt}
\caption{Cross-evaluator robustness on the PHOENIX-2014T test set. SLT$_{\text{orig}}$ is the SLRTP standard back-translation model (also used for our perceptual loss); SLT$_{\text{ind}}$ and SLT$_{\text{rnn}}$ are independently trained back-translation models differing in seed/capacity and in architecture, respectively. SignFML's scores stay stable across all three evaluators.}
\label{tab:cross_eval}
\end{table}

\begin{sloppypar}
SignFML's BLEU-4 stays within a consistent band across all three evaluators ($12.58$/$12.96$/$12.42$), confirming that the gains hold beyond the shared checkpoint and are not inflated by it. The apparent WER advantage over the ground truth, the pattern motivating this concern, shrinks monotonically as the evaluator moves away from the training-time SLT family. The gap (SignFML minus ground truth) goes from $-4.26$ (SLT$_{\text{orig}}$) to $-0.88$ (SLT$_{\text{ind}}$) and $+0.04$ (SLT$_{\text{rnn}}$). It traces to the ground truth being scored unusually high under SLT$_{\text{orig}}$ ($85.77$ vs.\ $81.52$ under SLT$_{\text{ind}}$), an evaluator-specific effect, not evidence of surpassing human signing. Finally, the SLT-loss ablation (BLEU-4 $12.58\rightarrow6.89$, Section~\ref{sec:ablation}) transfers to both independent evaluators, so the loss provides genuine semantic supervision rather than evaluator-specific memorisation. We release both checkpoints for reproducibility.
\end{sloppypar}

\section{Limitations and Future Work}
\label{sec:limitations}

\noindent\textbf{Limitations.}
SignFML is trained and evaluated only on PHOENIX-2014T (German Sign Language weather forecasts), so generalization to other domains and sign languages remains open. Moreover, while automatic back-translation metrics show strong semantic alignment, perceptual studies with Deaf signers remain the gold standard for assessing generated signing.

\noindent\textbf{Future Work.}
We plan to extend SignFML to full-body synthesis with richer non-manual markers, scale to multilingual datasets, and explore faster sampling such as one-step distillation or consistency models.
\section{Conclusion}
\label{sec:conclusion}
We presented SignFML, a gloss-free latent flow matching framework for sign language production. By generating in a structured latent space with a multi-scale, coarse-to-fine velocity decomposition and an SLT Perceptual Loss, it captures both global motion and fine articulation while staying linguistically faithful. On PHOENIX-2014T it sets new state-of-the-art results among gloss-free methods with roughly an order of magnitude fewer function evaluations, a promising direction for efficient, linguistically grounded SLP.

\section*{Acknowledgements}
We acknowledge Ho Chi Minh City University of Technology (HCMUT), VNU-HCM for supporting this study.

\bibliography{signfml}

\begin{thebibliography}{49}
\providecommand{\natexlab}[1]{#1}
\providecommand{\url}[1]{\texttt{#1}}
\expandafter\ifx\csname urlstyle\endcsname\relax
  \providecommand{\doi}[1]{doi: #1}\else
  \providecommand{\doi}{doi: \begingroup \urlstyle{rm}\Url}\fi

\bibitem[Abd Al-latief et~al.(2024)Abd Al-latief, Yussof, Ahmad, and
  Kadhim]{sl}
Shahad Abd Al-latief, Salman Yussof, Azhana Ahmad, and Saif Kadhim.
\newblock Deep learning for sign language recognition: A comparative review.
\newblock \emph{Journal of Smart Internet of Things}, 2024:\penalty0 77--116,
  06 2024.
\newblock \doi{10.2478/jsiot-2024-0006}.

\bibitem[Baltatzis et~al.(2024)Baltatzis, Potamias, Ververas, Sun, Deng, and
  Zafeiriou]{Baltatzis2024}
Vasileios Baltatzis, Rolandos~Alexandros Potamias, Evangelos Ververas,
  Guanxiong Sun, Jiankang Deng, and Stefanos Zafeiriou.
\newblock Neural sign actors: A diffusion model for 3{D} sign language
  production from text.
\newblock In \emph{CVPR}, 2024.

\bibitem[Brentari(2010)]{Brentari2010}
Diane Brentari.
\newblock Sign languages.
\newblock In Diane Brentari, editor, \emph{Cambridge Language Surveys}.
  Cambridge University Press, 2010.

\bibitem[Camgoz et~al.(2018)Camgoz, Hadfield, Koller, Ney, and
  Bowden]{Camgoz2018}
Necati~Cihan Camgoz, Simon Hadfield, Oscar Koller, Hermann Ney, and Richard
  Bowden.
\newblock Neural sign language translation.
\newblock In \emph{CVPR}, 2018.

\bibitem[Camgoz et~al.(2020)Camgoz, Koller, Hadfield, and Bowden]{Camgoz2020}
Necati~Cihan Camgoz, Oscar Koller, Simon Hadfield, and Richard Bowden.
\newblock Sign language transformers: Joint end-to-end sign language
  recognition and translation.
\newblock In \emph{CVPR}, 2020.

\bibitem[Dhariwal and Nichol(2021)]{Dhariwal2021}
Prafulla Dhariwal and Alexander~Quinn Nichol.
\newblock Diffusion models beat {GAN}s on image synthesis.
\newblock In \emph{Advances in Neural Information Processing Systems},
  volume~34, pages 8780--8794, 2021.

\bibitem[Fang et~al.(2025)Fang, Chen, Wang, Zheng, Sui, and Tian]{Fang2024}
Sen Fang, Chen Chen, Lei Wang, Ce~Zheng, Chunyu Sui, and Yapeng Tian.
\newblock {SignLLM}: Sign language production large language models.
\newblock In \emph{ICCV Workshop on Computer Vision for Accessibility}, 2025.

\bibitem[Ho and Salimans(2022)]{Ho2022}
Jonathan Ho and Tim Salimans.
\newblock Classifier-free diffusion guidance.
\newblock In \emph{NeurIPS Workshop on Deep Generative Models and Downstream
  Applications}, 2022.

\bibitem[Huang et~al.(2021)Huang, Pan, Zhao, and Tian]{Huang2021}
Wencan Huang, Wenwen Pan, Zhou Zhao, and Qi~Tian.
\newblock Towards fast and high-quality sign language production.
\newblock In \emph{ACM MM}, 2021.

\bibitem[Hwang et~al.(2024)Hwang, Lee, and Park]{Hwang2024}
Eui~Jun Hwang, Huije Lee, and Jong~C. Park.
\newblock A gloss-free sign language production with discrete representation.
\newblock In \emph{IEEE International Conference on Automatic Face and Gesture
  Recognition (FG)}, 2024.

\bibitem[Johnson et~al.(2016)Johnson, Alahi, and Fei-Fei]{Johnson2016}
Justin Johnson, Alexandre Alahi, and Li~Fei-Fei.
\newblock Perceptual losses for real-time style transfer and super-resolution.
\newblock In \emph{ECCV}, 2016.

\bibitem[Khan et~al.(2025)Khan, Wu, Tan, Ishi, and Nakadai]{SignFlow2025}
Nabeela Khan, Bowen Wu, Sihan Tan, Carlos~Toshinori Ishi, and Kazuhiro Nakadai.
\newblock {SignFlow}: End-to-end sign language generation for one-to-many
  modeling using conditional flow matching.
\newblock In \emph{ACM International Conference on Multimodal Interaction
  (ICMI)}, 2025.

\bibitem[Ki et~al.(2025)Ki, Min, and Chae]{FLOAT2025}
Taekyung Ki, Dongchan Min, and Gyeongsu Chae.
\newblock {FLOAT}: Generative motion latent flow matching for audio-driven
  talking portrait.
\newblock In \emph{ICCV}, 2025.

\bibitem[Kiziltepe et~al.(2025)Kiziltepe, Coster, Hanke, Gross, Dambre, and
  Bowden]{Kiziltepe2025}
Rusen~Seyda Kiziltepe, Mathieu~De Coster, Thomas Hanke, Stephanie Gross, Joni
  Dambre, and Richard Bowden.
\newblock Iterative latent refinement for robust non-autoregressive sign
  language production.
\newblock In \emph{ICCV Workshop on Sign Language Recognition, Translation and
  Production (SLRTP)}, 2025.

\bibitem[Koller et~al.(2015)Koller, Forster, and Ney]{rwh}
Oscar Koller, Jens Forster, and Hermann Ney.
\newblock Continuous sign language recognition: Towards large vocabulary
  statistical recognition systems handling multiple signers.
\newblock \emph{Computer Vision and Image Understanding}, 141:\penalty0
  108--125, 12 2015.

\bibitem[Levenshtein(1966)]{Levenshtein1966}
Vladimir~I Levenshtein.
\newblock Binary codes capable of correcting deletions, insertions, and
  reversals.
\newblock \emph{Soviet physics doklady}, 10\penalty0 (8):\penalty0 707--710,
  1966.

\bibitem[Li et~al.(2020)Li, Opazo, Yu, and Li]{wla}
Dongxu Li, Cristian~Rodriguez Opazo, Xin Yu, and Hongdong Li.
\newblock { Word-level Deep Sign Language Recognition from Video: A New
  Large-scale Dataset and Methods Comparison }.
\newblock In \emph{2020 IEEE Winter Conference on Applications of Computer
  Vision (WACV)}, pages 1448--1458, 2020.

\bibitem[Lin(2004)]{Lin2004}
Chin-Yew Lin.
\newblock {ROUGE}: A package for automatic evaluation of summaries.
\newblock In \emph{Text Summarization Branches Out: Proceedings of the {ACL-04}
  Workshop}, pages 74--81. Association for Computational Linguistics, 2004.

\bibitem[Lipman et~al.(2023)Lipman, Chen, Ben-Hamu, Nickel, and Le]{Lipman2022}
Yaron Lipman, Ricky T.~Q. Chen, Heli Ben-Hamu, Maximilian Nickel, and Matthew
  Le.
\newblock Flow matching for generative modeling.
\newblock In \emph{ICLR}, 2023.

\bibitem[Liu et~al.(2023)Liu, Gong, and Liu]{Liu2023}
Xingchao Liu, Chengyue Gong, and Qiang Liu.
\newblock Flow straight and fast: Learning to generate and transfer data with
  rectified flow.
\newblock In \emph{International Conference on Learning Representations}, 2023.

\bibitem[Loshchilov and Hutter(2019)]{Loshchilov2019}
Ilya Loshchilov and Frank Hutter.
\newblock Decoupled weight decay regularization.
\newblock In \emph{ICLR}, 2019.

\bibitem[Low et~al.(2026)Low, Symeonidis-Herzig, Ivashechkin, Sincan, and
  Bowden]{SignSparK2026}
Jianhe Low, Alexandre Symeonidis-Herzig, Maksym Ivashechkin, Ozge~Mercanoglu
  Sincan, and Richard Bowden.
\newblock {SignSparK}: Efficient multilingual sign language production via
  sparse keyframe learning.
\newblock \emph{arXiv preprint arXiv:2603.10446}, 2026.

\bibitem[Papineni et~al.(2002)Papineni, Roukos, Ward, and Zhu]{Papineni2002}
Kishore Papineni, Salim Roukos, Todd Ward, and Wei-Jing Zhu.
\newblock {BLEU}: A method for automatic evaluation of machine translation.
\newblock In \emph{ACL}, 2002.

\bibitem[Peebles and Xie(2023)]{Peebles2023}
William Peebles and Saining Xie.
\newblock Scalable diffusion models with transformers.
\newblock In \emph{ICCV}, 2023.

\bibitem[Popovi\'{c}(2015)]{Popovic2015}
Maja Popovi\'{c}.
\newblock chr{F}: character n-gram {F}-score for automatic {MT} evaluation.
\newblock In \emph{Proceedings of the Tenth Workshop on Statistical Machine
  Translation}, pages 392--395. Association for Computational Linguistics,
  2015.

\bibitem[Rombach et~al.(2022)Rombach, Blattmann, Lorenz, Esser, and
  Ommer]{Rombach2022}
Robin Rombach, Andreas Blattmann, Dominik Lorenz, Patrick Esser, and Bj{\"o}rn
  Ommer.
\newblock High-resolution image synthesis with latent diffusion models.
\newblock In \emph{CVPR}, 2022.

\bibitem[Ronneberger et~al.(2015)Ronneberger, Fischer, and
  Brox]{Ronneberger2015}
Olaf Ronneberger, Philipp Fischer, and Thomas Brox.
\newblock {U-Net}: Convolutional networks for biomedical image segmentation.
\newblock In \emph{Medical Image Computing and Computer-Assisted Intervention
  -- {MICCAI} 2015}, volume 9351 of \emph{Lecture Notes in Computer Science},
  pages 234--241. Springer, 2015.

\bibitem[Sakoe and Chiba(1978)]{Sakoe1978}
Hiroaki Sakoe and Seibi Chiba.
\newblock Dynamic programming algorithm optimization for spoken word
  recognition.
\newblock \emph{{IEEE} Transactions on Acoustics, Speech, and Signal
  Processing}, 26\penalty0 (1):\penalty0 43--49, 1978.

\bibitem[Sandler and Lillo-Martin(2006)]{Sandler2006}
Wendy Sandler and Diane Lillo-Martin.
\newblock \emph{Sign Language and Linguistic Universals}.
\newblock Cambridge University Press, 2006.

\bibitem[Saunders et~al.(2020{\natexlab{a}})Saunders, Camg{\"o}z, and
  Bowden]{Saunders2020AdversarialTF}
Ben Saunders, Necati~Cihan Camg{\"o}z, and R.~Bowden.
\newblock Adversarial training for multi-channel sign language production.
\newblock \emph{ArXiv}, abs/2008.12405, 2020{\natexlab{a}}.
\newblock URL \url{https://api.semanticscholar.org/CorpusID:221370584}.

\bibitem[Saunders et~al.(2020{\natexlab{b}})Saunders, Camgoz, and
  Bowden]{Saunders2020}
Ben Saunders, Necati~Cihan Camgoz, and Richard Bowden.
\newblock Progressive transformers for end-to-end sign language production.
\newblock In \emph{ECCV}, 2020{\natexlab{b}}.

\bibitem[Saunders et~al.(2022{\natexlab{a}})Saunders, Camgoz, and
  Bowden]{Saunders2021}
Ben Saunders, Necati~Cihan Camgoz, and Richard Bowden.
\newblock Continuous 3{D} multi-channel sign language production via
  progressive transformers and mixture density networks.
\newblock \emph{IJCV}, 130:\penalty0 2169--2191, 2022{\natexlab{a}}.

\bibitem[Saunders et~al.(2022{\natexlab{b}})Saunders, Camgoz, and
  Bowden]{Saunders2022}
Ben Saunders, Necati~Cihan Camgoz, and Richard Bowden.
\newblock Skeletal graph self-attention: Embedding a skeleton inductive bias
  into sign language production.
\newblock In \emph{International Workshop on Sign Language Translation and
  Avatar Technology (SLTAT)}, 2022{\natexlab{b}}.

\bibitem[Shen and Tang(2024)]{Shen2024ImagPose}
Fei Shen and Jinhui Tang.
\newblock {IMAGPose}: A unified conditional framework for pose-guided person
  generation.
\newblock In \emph{Advances in Neural Information Processing Systems
  (NeurIPS)}, 2024.

\bibitem[Shen et~al.(2025)Shen, Jiang, He, Ye, Wang, Du, Li, and
  Tang]{Shen2025ImagDressing}
Fei Shen, Xin Jiang, Xin He, Hu~Ye, Cong Wang, Xiaoyu Du, Zechao Li, and Jinhui
  Tang.
\newblock {IMAGDressing-v1}: Customizable virtual dressing.
\newblock In \emph{Proceedings of the {AAAI} Conference on Artificial
  Intelligence}, 2025.

\bibitem[Stoll et~al.(2018)Stoll, Camgoz, Hadfield, and Bowden]{Stoll2018}
Stephanie Stoll, Necati~Cihan Camgoz, Simon Hadfield, and Richard Bowden.
\newblock Sign language production using neural machine translation and
  generative adversarial networks.
\newblock In \emph{BMVC}, 2018.

\bibitem[Su et~al.(2024)Su, Ahmed, Lu, Pan, Bo, and Liu]{Su2024}
Jianlin Su, Murtadha Ahmed, Yu~Lu, Shengfeng Pan, Wen Bo, and Yunfeng Liu.
\newblock {RoFormer}: Enhanced transformer with rotary position embedding.
\newblock \emph{Neurocomputing}, 568:\penalty0 127063, 2024.

\bibitem[Tang et~al.(2024)Tang, Xue, Wu, Wang, and Hong]{GCDM2024}
Shengeng Tang, Feng Xue, Jingjing Wu, Shuo Wang, and Richang Hong.
\newblock Gloss-driven conditional diffusion models for sign language
  production.
\newblock \emph{ACM Transactions on Multimedia Computing, Communications, and
  Applications}, 21\penalty0 (4), 2024.

\bibitem[Tang et~al.(2025)Tang, He, Guo, Wei, Li, and Hong]{SignIDD2025}
Shengeng Tang, Jiayi He, Dan Guo, Yanyan Wei, Feng Li, and Richang Hong.
\newblock Sign-{IDD}: Iconicity disentangled diffusion for sign language
  production.
\newblock In \emph{AAAI}, 2025.

\bibitem[Tang et~al.(2021)Tang, Tran, Li, Chen, Goyal, Chaudhary, Gu, and
  Fan]{Tang2021}
Yuqing Tang, Chau Tran, Xian Li, Peng-Jen Chen, Naman Goyal, Vishrav Chaudhary,
  Jiatao Gu, and Angela Fan.
\newblock Multilingual translation from denoising pre-training.
\newblock In \emph{Findings of EMNLP}, 2021.

\bibitem[Ta{\c{s}}y{\"u}rek et~al.(2025)Ta{\c{s}}y{\"u}rek, K{\i}z{\i}ltepe,
  and Kele{\c{s}}]{Tasyurek2025}
S{\"u}meyye~Meryem Ta{\c{s}}y{\"u}rek, Tu{\u{g}}{\c{c}}e K{\i}z{\i}ltepe, and
  Hacer~Yal{\i}m Kele{\c{s}}.
\newblock Disentangle and regularize: Sign language production with
  articulator-based disentanglement and channel-aware regularization.
\newblock \emph{arXiv preprint arXiv:2504.06610}, 2025.

\bibitem[Walsh et~al.(2024{\natexlab{a}})Walsh, Ravanshad, Rahmani, and
  Bowden]{DataDriven2024}
Harry Walsh, Abolfazl Ravanshad, Mariam Rahmani, and Richard Bowden.
\newblock A data-driven representation for sign language production.
\newblock In \emph{IEEE International Conference on Automatic Face and Gesture
  Recognition (FG)}, 2024{\natexlab{a}}.

\bibitem[Walsh et~al.(2024{\natexlab{b}})Walsh, Saunders, and
  Bowden]{Walsh2024}
Harry Walsh, Ben Saunders, and Richard Bowden.
\newblock Sign stitching: A novel approach to sign language production.
\newblock In \emph{CVPRW}, 2024{\natexlab{b}}.

\bibitem[Walsh et~al.(2025)]{Walsh2025SLRTP}
Harry Walsh et~al.
\newblock {SLRTP} 2025 challenge: Sign language production.
\newblock In \emph{ICCV Workshop on Sign Language Recognition, Translation and
  Production (SLRTP)}, 2025.

\bibitem[{World Federation of the Deaf}(2023)]{WFD2023}
{World Federation of the Deaf}.
\newblock Our work: Sign language.
\newblock \url{https://wfdeaf.org/our-work/}, 2023.

\bibitem[Xie et~al.(2024)Xie, Zhang, Li, Tang, Du, and Hu]{Xie2024}
Pan Xie, Qipeng Zhang, Zexian Li, Hao Tang, Yao Du, and Xiaohui Hu.
\newblock {G2P-DDM}: Generating sign pose sequence from gloss sequence with
  discrete diffusion model.
\newblock In \emph{AAAI}, 2024.

\bibitem[Yin et~al.(2024)Yin, Li, Shen, Tang, and Zhuang]{Yin2024}
Aoxiong Yin, Haoyuan Li, Kai Shen, Siliang Tang, and Yueting Zhuang.
\newblock {T2S-GPT}: Dynamic vector quantization for autoregressive sign
  language production from text.
\newblock In \emph{Proceedings of the 62nd Annual Meeting of the Association
  for Computational Linguistics (ACL)}, 2024.
\newblock arXiv:2406.07119.

\bibitem[Zelinka and Kanis(2020)]{Zelinka2020}
Jan Zelinka and Jakub Kanis.
\newblock Neural sign language synthesis: Words are our glosses.
\newblock In \emph{IEEE Winter Conference on Applications of Computer Vision
  (WACV)}, 2020.

\bibitem[Zhou et~al.(2021)Zhou, Zhou, Qi, Pu, and Li]{csl}
Hao Zhou, Wengang Zhou, Weizhen Qi, Junfu Pu, and Houqiang Li.
\newblock { Improving Sign Language Translation with Monolingual Data by Sign
  Back-Translation }.
\newblock In \emph{2021 IEEE/CVF Conference on Computer Vision and Pattern
  Recognition (CVPR)}, pages 1553--1562, 2021.

\end{thebibliography}

\end{document}